\documentclass{midl} 

\usepackage{booktabs}
\usepackage{xcolor}

\newcommand{\dataset}{TRIAD-BC}
\newcommand{\method}{CoMuS}
\newcommand{\HE}{H\&E}

\usepackage{mwe} 
\jmlrvolume{-- Under Review}
\jmlryear{2027}
\jmlrworkshop{Full Paper -- MIDL 2027 submission}
\editors{Under Review for MIDL 2027}
\makeatletter
\renewcommand*{\@titlefoot}{}
\makeatother

\title[H\&E Meets IHC]{H\&E Meets IHC: A Registered Breast Cancer Dataset and Correspondence-Guided Multi-Stain Learning}

\midlauthor{\Name{Mehran Hosseinzadeh\nametag{$^{1}$}} \Email{mehran.hosseinzadeh@uni-tuebingen.de}\\
\Name{Hannes Armbruster\nametag
{$^{2}$}} \Email{hannes.armbruster@med.uni-tuebingen.de}\\
\Name{Johanna Kübler\nametag
{$^{1}$}} \Email{johanna.kuebler@student.uni-tuebingen.de}\\
\Name{Valay Bundele\nametag
{$^{1}$}} \Email{valay.bundele@uni-tuebingen.de}\\
\Name{Ivonne Aidee Montes Mojarro\nametag
{$^{2}$}} \Email{ivonne.montes@med.uni-tuebingen.de}\\
\Name{Isabell Götting\nametag
{$^{2}$}} \Email{isabell.goetting@med.uni-tuebingen.de}\\
\Name{Sven Ramroth-Mattern\nametag
{$^{2}$}} \Email{sven.ramroth-mattern@med.uni-tuebingen.de}\\
\Name{Andreas Hartkopf\nametag
{$^{2}$}} \Email{andreas.hartkopf@med.uni-tuebingen.de}\\
\Name{Tilman Schotte\nametag
{$^{2}$}} \Email{tilman.schotte@med.uni-tuebingen.de}\\
\Name{Falko Fend\nametag
{$^{2}$}} \Email{falko.fend@med.uni-tuebingen.de}\\
\Name{Annette Staebler\nametag
{$^{2}$}} \Email{annette.staebler@med.uni-tuebingen.de}\\
\Name{Hendrik P.A. Lensch\nametag
{$^{1}$}} \Email{hendrik.lensch@uni-tuebingen.de}\\
\addr $^{1}$ University of Tübingen \\
\addr $^{2}$ University Hospital of Tübingen \\
}

\begin{document}

\maketitle
\begin{abstract}
In routine breast cancer diagnostics, pathologists assess a tumor not only on the hematoxylin and eosin (\HE{}) slide but also on immunohistochemistry (IHC) stains. These include \mbox{Ki-67}, a marker measuring proliferation, and p53, a surrogate marker for TP53 mutational status, which is under evaluation as a potentially impactful diagnostic factor. Yet, most deep learning models predict slide-level outcomes from \HE{} alone, even when IHC slides were part of their pretraining, partly because no public data pair registered \HE{} and IHC images with slide-level labels. We introduce \dataset{}, a public dataset of 253 breast cancer specimens from 155 patients with registered \HE{}, Ki-67 and p53 slides, labeled for mitotic score, nuclear grade, TP53 mutation status and PR status. We further propose \method{}, a \textbf{Co}rrespondence-guided \textbf{Mu}lti-\textbf{S}tain pipeline. It pretrains a JEPA-based multi-stain patch encoder on unlabeled data using registration-based local objectives, and, at inference, its multiple instance learning (MIL) model lets every \HE{} patch attend to its registered IHC neighborhoods. On the held-out test split, \method{} ranks first on all four tasks, with a mean macro F1 score of 76.9 against 72.1 for the strongest of nine models covering \HE{} foundation models, multi-stain pretraining and multi-stain MIL.
\end{abstract}

\begin{keywords}
Multi-stain Digital Pathology, Breast Cancer, Multiple Instance Learning
\end{keywords}
\section{Introduction}
\label{sec:intro}

Digital pathology has turned glass slides into gigapixel whole-slide images (WSIs) and opened them to computational analysis.
Deep learning on WSIs now supports tasks from tumor detection and grading, including the mitotic score, to the prediction of TP53 and other molecular alterations from tissue morphology~\cite{veta2019predicting,coudray2018classification}.
Most methods follow multiple instance learning (MIL), in which a slide is represented as a bag of patch embeddings that a learned operator aggregates~\cite{ilse2018attention,lu2021data,shao2021transmil,li2021dual}, and the embeddings themselves have improved rapidly with foundation models pretrained on millions of patches~\cite{wang2022transformer,filiot2023scaling,chen2024towards,lu2024visual,zimmermann2024virchow2,wang2024pathology}, on top of which slide encoders such as TITAN aggregate whole slides~\cite{ding2025multimodal}.
Almost all of this progress, however, has been developed and evaluated on hematoxylin and eosin (\HE{}) slides, which are only one part of the evidence that pathologists rely on.

In clinical practice, diagnosis is an ongoing process in which further stains are requested as new questions arise.
For breast cancer, the \HE{} slide establishes the diagnosis and the histological evaluation, while immunohistochemistry (IHC) adds targeted information, such as Ki-67 staining, which marks proliferating cells~\cite{nielsen2021assessment}.
Recently, p53 staining, whose pattern serves as a surrogate for TP53 mutations, has also been explored and shown effective in breast cancer studies~\cite{armbruster2024aberrant}.
Pathologists read these serial sections side by side and relate the staining to the morphology at the same location.
Each IHC slide thus gives an explicit, spatially resolved hint about properties that are impossible to evaluate on \HE{} alone, such as proliferation and gene mutations.

Current deep models largely neglect this multi-stain workflow or make limited use of spatial cross-stain relations.
Recent foundation models include IHC in their pretraining data~\cite{chen2024towards,zimmermann2024virchow2}, but their evaluations treat each slide independently and focus on \HE{} tasks.
Multi-stain pretraining methods use IHC slides as additional views to shape the \HE{} features; MADELEINE aligns IHC and \HE{} slides with a contrastive loss and graph optimal transport on feature similarity~\cite{jaume2024multistain}, and CSCL attends across stains at single registered locations~\cite{zhang2025cross}; in both, the downstream model receives only \HE{} input.
Fusion models combine stains at inference through graph message passing~\cite{dwivedi2022multi}, IHC-guided attention~\cite{duanmu2022spatial} or stain-specific networks~\cite{foersch2023multistain}, and multi-stain MIL models MUSTANG and BioX-CPath were developed for other diseases and operate on unregistered slide stacks~\cite{gallagher2023mustang,gallagher2025biox}.
These models either ignore spatial correspondence or reduce it to a single tile.
How much explicit IHC input helps slide-level prediction in breast cancer, and how it should be combined with \HE{} remains unclear.

A central reason for this gap is the lack of suitable publicly available data for such analysis.
Breast cancer cohorts with rich slide-level labels, like TCGA-BRCA and BCNB, contain \HE{} slides only~\cite{thennavan2021molecular,xu2021predicting}.
On the other hand, ACROBAT provides 4,212 breast cancer WSIs with \HE{} and 4 IHC stains but only registration landmarks~\cite{weitz2023multi}, so it has mainly served for pretraining.
Other registered datasets target IHC scoring or virtual staining~\cite{liu2022bci,li2023adaptive}, while IMPRESS and HANCOCK pair immune stains or tissue microarrays with clinical labels~\cite{huang2023artificial,dorrich2025multimodal}.
Without registered \HE{} and IHC slides that carry slide-level labels, multi-stain models cannot be trained or evaluated on multi-stain tasks.

In this work, we address both the data gap and the modeling gap.
First, we introduce \dataset{}, a dataset of 253 breast cancer specimens from 155 patients with registered \HE{}, Ki-67 and p53 WSIs and labels for mitotic score, nuclear grade, TP53 mutation status and progesterone receptor (PR) status.
To the best of our knowledge, it is the first public breast cancer dataset of registered \HE{} and IHC whole slides with labels for these tasks.
Second, we pretrain a multi-stain patch encoder on ACROBAT with objectives defined on registered patch neighborhoods and transfer it to \dataset{}, including the p53 stain that ACROBAT does not contain.
Third, we extend the single-stain MIL model DQMIL~\cite{holdenried2023dual} with local cross-stain attention and task-specific stain gates, so that every \HE{} patch attends to its registered IHC neighborhoods at inference.
Against nine baselines from three families, the resulting pipeline, our Correspondence-guided Multi-Stain learning pipeline \method{}, achieves superior performance across all four tasks, showcasing the benefits of multi-stain inference in breast cancer diagnosis tasks.

\section{The \dataset{} Dataset}
\label{sec:dataset}
To measure what IHC slides add to slide-level prediction beyond the \HE{} slide, \dataset{} provides registered WSIs of stains used in diagnosis together with slide-level annotations.

\paragraph{Cohort.}
\begin{figure}[t]
\begin{minipage}[t]{0.465\linewidth}
  \vspace{0pt}
  {\centering\includegraphics[width=\linewidth]{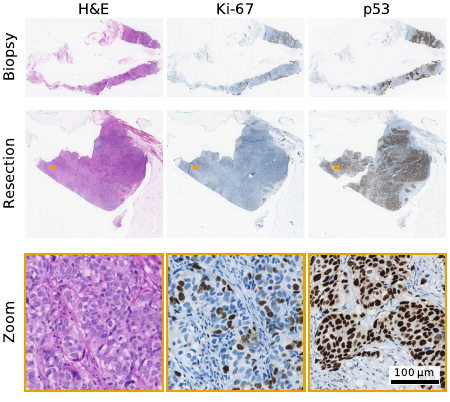}\par}
  \caption{Examples from \dataset{}.}
  \label{fig:dataset}
\end{minipage}\hfill
\begin{minipage}[t]{0.52\linewidth}
  \makeatletter\def\@captype{table}\makeatother
  \caption{Composition of \dataset{} in patient-disjoint splits.}
  \label{tab:labels}
  {\centering\setlength{\tabcolsep}{2pt}
  \begin{tabular}{c|l|c|c|c|c}
  \hline
  \bfseries & \bfseries Category & \bfseries Train & \bfseries Val & \bfseries Test & \bfseries Total\\
  \hline
  \raisebox{-.5\baselineskip}[0pt][0pt]{Specimens} & biopsy & 71 & 28 & 33 & 132\\
   & resection & 62 & 27 & 32 & 121\\
  \hline
  \raisebox{-.5\baselineskip}[0pt][0pt]{Mitotic} & 1 & 56 & 27 & 27 & 110\\
  \raisebox{-.5\baselineskip}[0pt][0pt]{score} & 2 & 42 & 16 & 20 & 78\\
   & 3 & 35 & 12 & 18 & 65\\
  \hline
  Nuclear & 2 & 54 & 21 & 28 & 103\\
  grade & 3 & 79 & 34 & 37 & 150\\
  \hline
  TP53 & wild-type & 81 & 31 & 37 & 149\\
  status & mutated & 52 & 24 & 28 & 104\\
  \hline
  PR & negative & 43 & 19 & 19 & 81\\
  status & positive & 90 & 36 & 46 & 172\\
  \hline
  \end{tabular}\par}
\end{minipage}
\end{figure}

\dataset{} is a retrospective cohort containing 253 specimens from 155 patients, namely 132 core-needle biopsies and 121 surgical resections, with both specimen types available for 98 patients.
Each specimen has one \HE{} and two IHC WSIs from serial sections of the same block, stained for Ki-67 and for p53.

\paragraph{Digitization and registration.}
Slides are scanned at $20\times$,
and the IHC slides are registered to their \HE{} slide using VALIS~\cite{gatenbee2023virtual}.
Specimens whose registration failed on visual inspection were excluded, and \appendixref{app:data} quantifies the remaining registration errors.
\figureref{fig:dataset} shows two registered specimens.
Tissue is segmented using HEST~\cite{jaume2024hest}, an \HE{}-trained segmentation model. In cases where the given segmentation model misses pale IHC tissue, each IHC mask is combined with the registered \HE{} mask and a saturation check on the IHC slide to recover the unsegmented regions.
Tiling into $256\times256$ patches at $10\times$ yields 681,232 \HE{} patches, with a median of 482 per biopsy and 5,022 per resection.

\paragraph{Labels and splits.}
The mitotic score ranges from 1 to 3, and nuclear grade is binary (2 vs.\ 3), since no specimen has grade 1.
TP53 mutation status is determined by next-generation sequencing, and progesterone receptor (PR) status by routine PR immunohistochemistry, which is positive when at least 1\% of the tumor nuclei stain~\cite{allison2020estrogen}.
We split the specimens at the patient level into 133, 55, and 65 for training, validation and testing, stratified over the tasks (\tableref{tab:labels}).
More details about the data are provided in \appendixref{app:data}.

\section{Method}
\label{sec:method}

\begin{figure}[t]
\floatconts
  {fig:method}
  {\caption{Overview of \method{}. (a) Registered WSIs are tiled, encoded, and linked across stains by a correspondence index. (b) JEPA-based multi-stain encoder pretraining on ACROBAT. (c) Multi-stain MIL on \dataset{} with the frozen encoder.}}
  {\includegraphics[width=\linewidth]{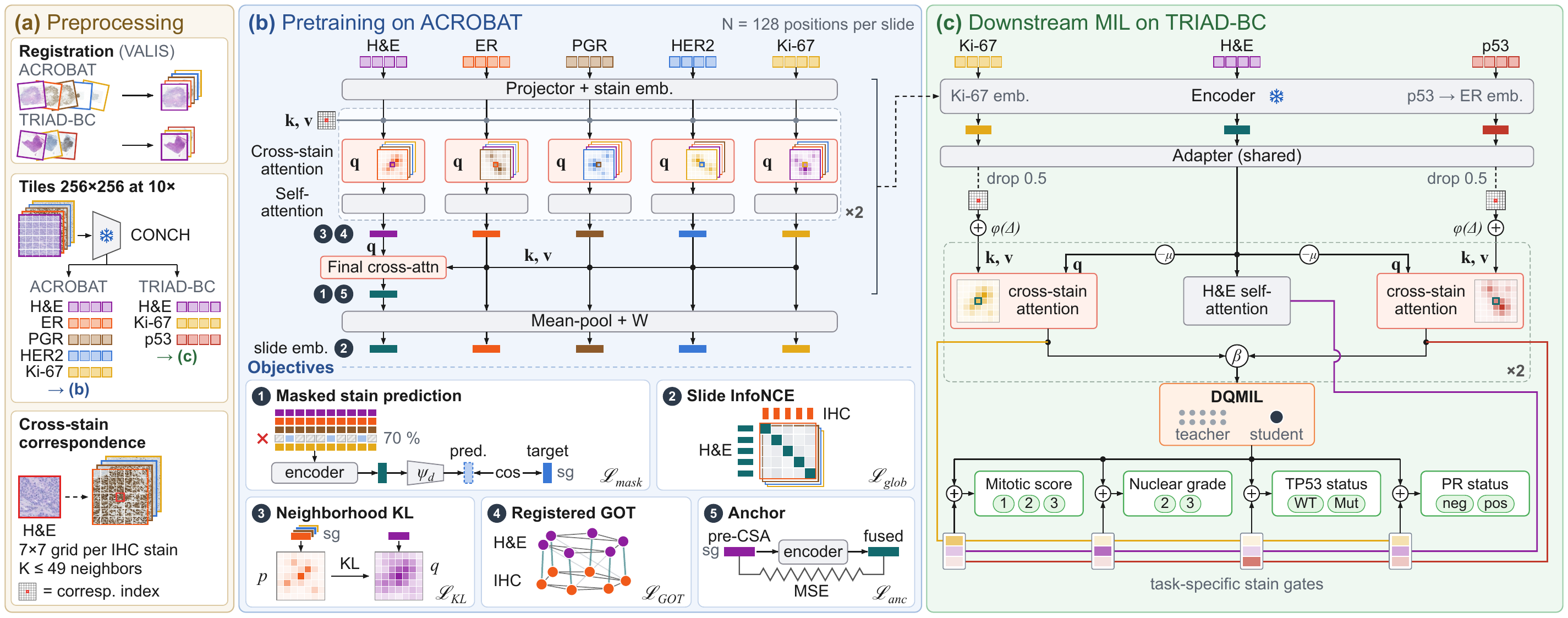}}
\end{figure}

\method{} uses registration at three stages, as illustrated in \figureref{fig:method}.
Preprocessing turns registered slides into a cross-stain correspondence index (\sectionref{sec:method_corr}). A JEPA-based multi-stain encoder is pretrained on ACROBAT with objectives defined on these correspondences (\sectionref{sec:method_pretrain}).
Finally, a multi-stain MIL model on top of the frozen encoder lets every \HE{} patch attend to its registered IHC neighborhoods at inference (\sectionref{sec:method_mil}).

\subsection{Cross-Stain Correspondences}
\label{sec:method_corr}
Registration places all slides of a specimen in one coordinate frame, but the patch grids of different stains do not coincide, due to misplacements among layers of specimens and imperfect alignments.
We therefore link patches across stains through a correspondence index (\figureref{fig:method}a).
Let patch $i$ of stain $s$ have its center $\mathbf{x}_i^s$ in the registered frame and a CONCH feature $\mathbf{f}_i^s$.
For a target stain $t\neq s$ with patch set $\mathcal{P}_t$, the anchor of $i$ is the closest target patch defined as
$
a_t(i) = \arg\min_{j\in\mathcal{P}_t} \lVert \mathbf{x}_j^t - \mathbf{x}_i^s \rVert_2 ,
$
accepted if it lies within $r=3$ patch strides $\delta$, and the neighborhood of $i$, $\mathcal{N}_t(i)$, is the $7\times7$ grid of target patches around the anchor,
which holds at most 49 patches.
We build the correspondence index of ACROBAT in the same way, after registering its IHC slides to the \HE{} slide with VALIS, so that pretraining and MIL rely on similarly defined neighborhoods.

\subsection{Correspondence-Guided Multi-Stain Pretraining}
\label{sec:method_pretrain}
The second stage learns patch representations in which each stain draws on the registered neighborhoods of the other stains.
Our encoder (\figureref{fig:method}b) keeps one stream per each ACROBAT stain, connects streams only through registered neighborhoods, and is trained with objectives using the correspondence index at the slide, neighborhood, and patch level.
\paragraph{Local Cross-stream Attention Encoder.} 
Each CONCH feature is concatenated with a learnable stain embedding $\mathbf{e}_s$ and mapped by a shared projector $P$ to a 128-dimensional token, $\mathbf{z}_i^s = P([\mathbf{f}_i^s;\mathbf{e}_s])$.
In every training step, we sample $N=128$ \HE{} positions with valid correspondences per slide, and $\mathbf{z}_i^t$ denotes the token of the anchor $a_t(i)$ in IHC stain $t$.
The encoder runs one stream per stain of the case, with weights shared across streams.
In each stream block, every token first attends to its registered neighborhoods in the other stains, with up to 49 keys per stain under a single softmax, and then to the $N$ tokens of its own stream, which yields the enriched tokens $\hat{\mathbf{z}}_i^s$.
Two final cross-attention blocks let each enriched \HE{} token query the enriched IHC tokens at its position and yield the fused \HE{} token $\tilde{\mathbf{z}}_i$. Slide embeddings are obtained per stain by mean pooling and a shared MLP.

\paragraph{Masked stain prediction.}
The joint-embedding predictive architecture (JEPA)~\cite{assran2023self} learns semantic features by predicting the representation of a hidden part of the input from its visible context.
We hide a whole stain, so that the fused \HE{} token must infer it from the \HE{} morphology and the other stains, which also prepares the encoder for missing stains on \dataset{}.
When at least two IHC stains are present, we remove the stream of a random stain $d$ and hide its neighborhoods from the other streams at a random subset $\mathcal{M}$ of 70\% of the positions in slides that contain $d$.
In a second pass, a stain-specific MLP $\psi_d$ maps each fused \HE{} token $\tilde{\mathbf{z}}_i^{\setminus d}$ without stain $d$ to the hidden token, minimizing the loss:
$
\mathcal{L}_{\mathrm{mask}} = \frac{1}{|\mathcal{M}|}\sum_{i\in\mathcal{M}} \Bigl(1 - \cos\bigl(\psi_d(\tilde{\mathbf{z}}_i^{\setminus d}),\, \mathrm{sg}(\mathbf{z}_i^{d})\bigr)\Bigr).
$
The stop-gradient keeps the target fixed, so the encoder cannot make the task easier by changing the tokens it has to predict.

\paragraph{Global alignment.}
All slides of a case represent the same tissue, so slide-level summaries should agree even where the registration is locally imprecise. Thus, we align the \HE{} and IHC slide embeddings of the same case with a symmetric InfoNCE loss~\cite{oord2018representation}:
\begin{equation}\label{eq:glob}
\mathcal{L}_{\mathrm{glob}}^{t} = -\frac{1}{2B_t}\sum_{b=1}^{B_t}\biggl[\log\frac{e^{S_{bb}}}{\sum_{b'}e^{S_{bb'}}} + \log\frac{e^{S_{bb}}}{\sum_{b'}e^{S_{b'b}}}\biggr], \qquad S_{bb'} = \frac{\cos\bigl(\bar{\mathbf{z}}_b^{\mathrm{HE}},\bar{\mathbf{z}}_{b'}^{t}\bigr)}{\tau},
\end{equation}
where $b$ and $b'$ index the $B_t$ cases of the batch that contain stain $t$, so that $S_{bb}$ scores the matching \HE{} and stain-$t$ slides of case $b$, and $\tau=0.001$.

\paragraph{Local neighborhood distillation.}
Global alignment does not tell an \HE{} patch what the IHC stains show at its own location, although this local staining is what pathologists relate to the morphology.
A neighborhood distillation term thus transfers the local structure of each IHC slide into the \HE{} stream.
For position $i$ and stain $t$, the enriched IHC and \HE{} tokens define a teacher and a student distribution over the same registered neighbors:
\begin{equation}\label{eq:kl}
p_t(j\,|\,i) = \operatorname{softmax}_{j\in\mathcal{N}_t(i)}\!\Bigl(\frac{\cos(\hat{\mathbf{z}}_i^{t}, \mathbf{z}_j^t)}{\tau_T}\Bigr), \qquad
q_t(j\,|\,i) = \operatorname{softmax}_{j\in\mathcal{N}_t(i)}\!\Bigl(\frac{\cos(\hat{\mathbf{z}}_i^{\mathrm{HE}}, \mathbf{z}_j^t)}{\tau_S}\Bigr),
\end{equation}
and $\mathcal{L}_{\mathrm{KL}}^{t}$ averages $\mathrm{KL}\bigl(\mathrm{sg}(p_t(\cdot\,|\,i))\,\Vert\,q_t(\cdot\,|\,i)\bigr)$ over sampled positions, with the stop-gradient operator $\mathrm{sg}$, $\tau_T=0.05$ and $\tau_S=0.1$.
The \HE{} token thus learns which IHC neighbors resemble the IHC patch at $i$, and since the target spreads over a small neighborhood, small registration errors only shift probability mass between neighbors.

\paragraph{Correspondence-guided GOT.}
Beyond the registered neighborhood of each patch, the \HE{} and IHC tokens should also agree in how patches relate to each other across the slide, as all stains of a case share one tissue structure.
We further align the enriched \HE{} and IHC tokens with graph optimal transport (GOT)~\cite{chen2020graph}, which sums a Wasserstein distance $D_{\mathrm{W}}$ between the two token sets and a Gromov--Wasserstein distance $D_{\mathrm{GW}}$ between their pairwise relations.
As used in MADELEINE~\cite{jaume2024multistain}, GOT relies on feature similarity alone and can match patches that look alike but lie far apart, such as two tumor regions of one slide.
We therefore add a registration prior to the Wasserstein cost:
\begin{equation}\label{eq:got}
\mathcal{L}_{\mathrm{GOT}}^{t} = D_{\mathrm{W}}\bigl(\hat{\mathbf{Z}}^{\mathrm{HE}},\hat{\mathbf{Z}}^{t};\mathbf{C}\bigr) + D_{\mathrm{GW}}\bigl(\hat{\mathbf{Z}}^{\mathrm{HE}},\hat{\mathbf{Z}}^{t}\bigr), \qquad
C_{ij} = c_{ij} - \lambda \exp\bigl(-\lVert\mathbf{x}_i-\mathbf{x}_j\rVert_2^2/\sigma^2\bigr),
\end{equation}
where $\hat{\mathbf{Z}}^{s}$ collects the enriched tokens of the $N$ positions, $c_{ij}$ is the thresholded cosine distance between $\hat{\mathbf{z}}_i^{\mathrm{HE}}$ and $\hat{\mathbf{z}}_j^{t}$, $\mathbf{x}_i$ is the registered location of position $i$, and $\lambda=0.3$.
The prior favors registered and nearby pairs, so the transport plan follows the registration where the features agree, while $D_{\mathrm{GW}}$ keeps the relations between patches consistent.
\paragraph{Anchor term.}
Finally, in order to let IHC context and cross-stain objectives add to the \HE{} content of the fused tokens rather than overwrite it, $\mathcal{L}_{\mathrm{anc}}$ penalizes the mean squared error between $\tilde{\mathbf{z}}_i$ and the stop-gradient \HE{} tokens $\mathrm{sg}(\mathbf{z}_i^{\mathrm{HE}})$ before cross-stain attention.

\paragraph{Transfer to \dataset{}.}
The frozen encoder is applied to \dataset{} with its own correspondence index.
Ki-67 reuses its ACROBAT stain embedding, and p53, absent from ACROBAT, reuses that of ER, another nuclear marker.
The \HE{} tokens $\tilde{\mathbf{z}}_i$ and the enriched Ki-67 and p53 tokens $\hat{\mathbf{z}}_j^{t}$ of patches form the MIL input.

\subsection{Multi-Stain MIL with Neighborhood Cross-Stain Attention}
\label{sec:method_mil}
We build the downstream model on DQMIL~\cite{holdenried2023dual}, a Perceiver with 256 teacher latents that summarize the bag and a student query that learns to reproduce the teacher predictions, and extend it to multiple stains and tasks (\figureref{fig:method}c).
A bag holds the \HE{} tokens $\mathbf{h}_i$ and the IHC tokens $\mathbf{u}_j^t$ of the stains $t\in\{\textrm{Ki-67},\mathrm{p53}\}$, accessed through the neighborhoods $\mathcal{N}_t(i)$, all passed through one shared linear adapter.

\paragraph{Neighborhood cross-stain attention.}
For each stain $t$, every \HE{} token attends to its registered neighborhood (shown for a single head),
\begin{equation}\label{eq:ncsa_update}
\mathbf{h}_i^{t} = \mathbf{h}_i + m_i^t\,\mathbf{W}_o \sum_{j\in\mathcal{N}_t(i)} \operatorname{softmax}_{j}\!\Bigl(\frac{\mathbf{q}_i^{\top}\mathbf{W}_k\mathbf{u}_j^t}{\sqrt{d}}\Bigr)\,\mathbf{W}_v\bigl(\mathbf{u}_j^t + \phi_t(\boldsymbol{\Delta}_{ij})\bigr),
\end{equation}
followed by a feed-forward layer, where $m_i^t=0$ for patches without a correspondence in stain $t$ and $\phi_t$ is a small MLP that embeds the offset $\boldsymbol{\Delta}_{ij}$ of neighbor $j$ from the registered location of patch $i$.
The offsets enter only the values, so that the attention weights depend on content.
The queries $\mathbf{q}_i = \mathbf{W}_q(\mathbf{h}_i - \bar{\mathbf{h}})$ are centered by the mean $\bar{\mathbf{h}}$ of the \HE{} tokens with a correspondence, since a component shared by all queries of a slide would otherwise dominate the logits and make all patches attend to the same neighbors. After each round of the separate attention heads, the stain-wise outputs are fused per patch with learned softmax weights over the stains, which gives the query of the next round.
A parallel self-attention layer over the \HE{} tokens provides an \HE{} stream.

\paragraph{Task-specific stain gates.}
Fused tokens are the context of the Perceiver, which is shared among tasks, but each task depends on different stains, as proliferation is visible in Ki-67 and TP53 status relates to p53.
Hence, for each task $\kappa$, we mix the mean-pooled and projected stream outputs $\mathbf{c}_s$, $s\in\{\textrm{Ki-67},\mathrm{p53},\mathrm{H\&E}\}$, into $\mathbf{c}_{\kappa} = \sum_{s} \operatorname{softmax}(\mathbf{g}_{\kappa})_s\,\mathbf{c}_s$ with learned weights $\mathbf{g}_{\kappa}$, and add $\mathbf{c}_{\kappa}$ to the pooled teacher and student representations before the task $\kappa$ head.

\paragraph{Training objective.}
The teacher is trained by focal loss~\cite{lin2017focal}, and the student is updated by self-distillation:
\begin{equation}\label{eq:mil_loss}
\mathcal{L}_{\mathrm{MIL}} = \sum_{\kappa}\Bigl[\mathrm{FL}\bigl(\hat{\mathbf{y}}_{\kappa}^{T}, y_{\kappa}\bigr) + \lambda_{\kappa}\,\mathrm{CE}\bigl(\sigma(\hat{\mathbf{y}}_{\kappa}^{T}), \hat{\mathbf{y}}_{\kappa}^{S}\bigr)\Bigr] + \mu\,\bigl\lVert \bar{\mathbf{x}}^{T} - \mathbf{x}^{S} \bigr\rVert_2 ,
\end{equation}
where $\mathrm{FL}$ is the focal loss$, \hat{\mathbf{y}}^{T}$ and $\hat{\mathbf{y}}^{S}$ are the teacher and student logits, $\sigma$ is the softmax, and $\bar{\mathbf{x}}^{T}$ and $\mathbf{x}^{S}$ are the mean teacher latent and the student feature.
We set $\lambda_{\kappa}=2$ for the morphological tasks, $\lambda_{\kappa}=5$ for molecular tasks, and $\mu=1$. During training, each IHC stain is dropped with probability $p=0.5$, with at least one kept.

\section{Results}
\label{sec:results}
\begin{table}[t]
\floatconts
  {tab:main}%
  {\caption{Comparison on the \dataset{} test split: macro F1 and recall (Rec.) in \%, mean over three seeds, $\pm$ std for the mean F1. All models use the same MIL recipe and multi-stain MIL methods CONCH features. Best in bold, second best underlined.}}
  {\setlength{\tabcolsep}{4.5pt}\setlength{\aboverulesep}{0pt}\setlength{\belowrulesep}{0pt}%
  \begin{tabular}{l|cc|cc|cc|cc|cc}
\toprule
& \multicolumn{2}{c|}{Mean} & \multicolumn{2}{c|}{Mit.} & \multicolumn{2}{c|}{NG} & \multicolumn{2}{c|}{TP53} & \multicolumn{2}{c}{PR}\\
Method & F1 & Rec. & F1 & Rec. & F1 & Rec. & F1 & Rec. & F1 & Rec.\\
\midrule
\multicolumn{11}{l}{\textit{Foundation models (\HE{} only)}}\\
CONCH & 71.1\,{$\pm$1.1} & 71.6 & 53.4 & 54.7 & 67.8 & 67.9 & 81.0 & 80.5 & 82.1 & 83.5\\
UNI2-h & 71.5\,{$\pm$1.2} & 71.9 & \underline{55.9} & \underline{57.4} & 68.0 & 68.5 & 76.1 & 75.8 & \underline{86.2} & \underline{85.9}\\
Virchow2 & \underline{72.1}\,{$\pm$2.3} & \underline{72.6} & \underline{55.9} & 56.9 & \underline{69.3} & \underline{69.7} & \underline{81.3} & \underline{81.0} & 81.9 & 82.6\\
Phikon-v2 & 69.6\,{$\pm$1.1} & 69.9 & 53.7 & 55.1 & 62.1 & 62.2 & 80.1 & 79.6 & 82.6 & 82.6\\
TITAN & 69.5\,{$\pm$0.1} & 69.6 & 52.5 & 54.1 & 67.3 & 67.2 & 78.7 & 78.4 & 79.3 & 78.8\\
\midrule
\multicolumn{11}{l}{\textit{Multi-stain pretraining (\HE{} only)}}\\
MADELEINE & 63.5\,{$\pm$1.3} & 64.2 & 45.9 & 48.5 & 59.8 & 60.4 & 70.6 & 70.3 & 77.9 & 77.5\\
CSCL & 65.7\,{$\pm$1.0} & 66.8 & 40.3 & 41.8 & 67.7 & 69.3 & 75.8 & 75.5 & 79.2 & 80.6\\
\midrule
\multicolumn{11}{l}{\textit{Multi-stain MIL (\HE{}, Ki-67 and p53)}}\\
MUSTANG & 70.1\,{$\pm$1.8} & 70.5 & 47.4 & 49.8 & 68.2 & 68.5 & 80.4 & 80.1 & 84.3 & 83.7\\
BioX-CPath & 68.6\,{$\pm$4.5} & 70.3 & 46.2 & 51.0 & 67.8 & 68.5 & 76.2 & 76.1 & 84.1 & 85.4\\
\midrule
\method{} (ours) & \textbf{76.9}\,{$\pm$0.4} & \textbf{76.6} & \textbf{62.6} & \textbf{62.5} & \textbf{71.8} & \textbf{72.8} & \textbf{82.8} & \textbf{81.8} & \textbf{90.5} & \textbf{89.4}\\
\bottomrule
\end{tabular}}
\end{table}

\paragraph{Experimental Setup.}
We employ ACROBAT in pretraining only, without its registration landmark annotations.
Following MADELEINE, we use all 1,048 cases with an \HE{} slide and at least one IHC slide registered by our preprocessing, that is, 3,730 WSIs (1,048 \HE{}, 743 ER, 741 Ki-67, 734 PGR and 464 HER2). Our dataset, \dataset{}, is used for downstream training, model selection and testing on all four tasks.
All models are trained for 50 epochs with three seeds, and the checkpoint with the highest mean macro validation F1 score is evaluated on the test split, with MIL parameters selected by validation mean F1 score in late training epochs. We report macro F1 score and macro recall per task and on average. Mean and per-task accuracies are further reported in \appendixref{app:accuracy}.

\paragraph{Cross-stain Correspondences.}
Since cross-stain components rely on the correspondence index, we report its coverage: on average, 96.5\% of the \HE{} patches of a specimen have a Ki-67 anchor, 96.4\% a p53 anchor and 94.8\% both.
A neighborhood holds 37 of the 49 possible patches on average, with fewer in thin biopsy cores (31) than in resections (43).
Coverage shows that registered context exists for nearly every \HE{} patch, enabling our pretraining and MIL pipeline to leverage spatially co-located features among the stains.
\paragraph{Quantitative Results.}
\label{sec:comparison}
\tableref{tab:main} compares \method{} with models from three families, where it
ranks first on every task and metric, with a mean F1 score of 76.9 against 72.1 for the best baseline, Virchow2.
The baselines are uneven across tasks: Virchow2 leads on three but ranks sixth on PR status, while UNI2-h leads on PR status but has the weakest TP53 score among the foundation models.
With all \HE{}-only models sharing the MIL recipe, our gain stems from the IHC and how it is linked to the \HE{} slide, and its size follows how much IHC adds to \HE{}.
It is largest for the mitotic score (6.7\%), as Ki-67 marks all proliferating cells while \HE{} shows only sparse mitotic figures, and smallest for TP53 status (1.5\%), which is reflected in \HE{} through its link to high-grade tumors~\cite{hwang2024clinical}.
PR status gains 4.3\%, showing neighborhood distillation from the PGR slides in pretraining.

Access to IHC slides alone does not explain this gain, as both multi-stain families fall below the best \HE{} foundation models.
MADELEINE and CSCL score lowest because they use the IHC slides only to train an \HE{} encoder, so Ki-67 and p53 patterns must be inferred from \HE{} at inference, and MADELEINE stays below \method{} even with other DQMIL configuration (\appendixref{app:distill_baselines}).
MUSTANG and BioX-CPath receive all three stains and the same CONCH features from which \method{} starts, yet their mitotic scores fall even below that of \HE{}-only CONCH.
They join all stains in one graph and learn the relations between stains from slide labels alone, whereas \method{} anchors every \HE{} patch to its registered IHC neighborhoods. This gap persists even when both receive our tokens.

\begin{figure}[t]
\floatconts
  {fig:mitotic_stain_maps}
  {\caption{Evidence added by IHC stains to the mitotic score prediction in one resection (true and predicted score 2). Top: registered slides with the zoomed region boxed. Bottom: each zoomed IHC region next to the evidence it adds through cross-stain attention (gradient times activation). Red outlines mark the top 2\% of the Ki-67 evidence, which lies on Ki-67-positive tumor, whereas p53 adds less.}}
  {\includegraphics[width=0.95\linewidth]{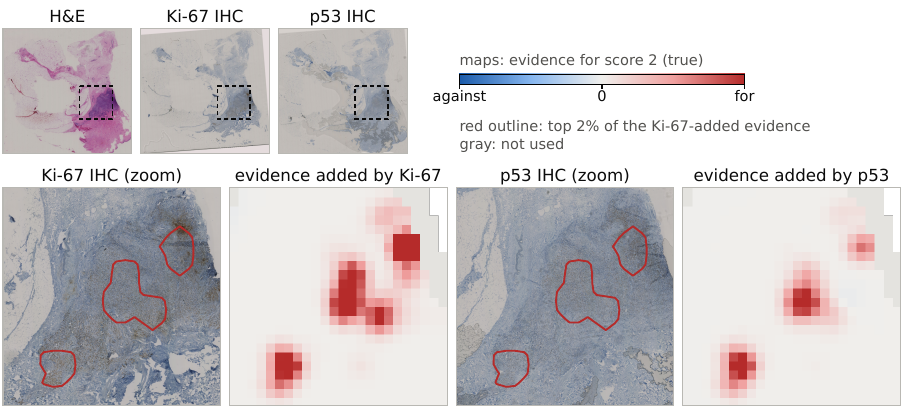}}
\end{figure}
\paragraph{Qualitative Results.}
\figureref{fig:mitotic_stain_maps} shows the evidence that IHC stains add to the mitotic score prediction in one resection.
Each cross-stain stream outputs the \HE{} patch token plus an update computed from its stain, so an evidence map of a whole stream mostly reflects the shared \HE{} token: across the test resections, the Ki-67 and p53 stream maps have a median rank correlation of 0.91 for the mitotic score and 0.86 for NG.
We therefore map only the update of each stain, which differs between the two (median correlation 0.10 and 0.26).
In this example, the evidence added by Ki-67 lies on the most Ki-67+ tumor tiles (AUROC 0.79--0.87 for the 10\% most Ki-67-positive tiles, against 0.46--0.50 for the most p53-positive ones), and 14 of its 30 strongest tiles are shared by all seeds.
At the same tiles, p53 adds only 37.7\% of the Ki-67 evidence.
Removing Ki-67 changes the call to score 1, whereas removing p53 does not, so Ki-67 drives the correct mitotic call.
\appendixref{app:qualitative} analyzes stain use per task, the highest-evidence patches, the localization of TP53 evidence, and the specimens in which IHC changes the call against the \HE{}-only CONCH model.
\begin{table}[t]
\floatconts
  {tab:ablations}%
  {\caption{Ablations on the test split, pretraining components shown in (a) and MIL settings in (b). Values are macro F1 in \% averaged over seeds; dropout is the stain dropout.}}
  {\subtable[Pretraining Ablations][c]{\label{tab:abl_pretrain}%
  {\setlength{\tabcolsep}{1.5pt}\setlength{\aboverulesep}{0pt}\setlength{\belowrulesep}{0pt}%
  \begin{tabular}{l|c|cccc}
  \toprule
  w/o & Mean & Mit. & NG & TP53 & PR\\
  \midrule
  anchor term & 69.7 & 56.3 & 70.1 & 77.5 & 75.0\\
  local objectives & 73.4 & 55.9 & 72.8 & 78.9 & 85.9\\
  distillation & 74.6 & \textbf{62.9} & \textbf{73.8} & 78.8 & 83.1\\
  GOT prior & 75.3 & 59.7 & 70.6 & 81.6 & 89.2\\
  stain prediction & 75.4 & 59.9 & 71.1 & 82.6 & 88.1\\
  \midrule
  \method{} & \textbf{76.9} & 62.6 & 71.8 & \textbf{82.8} & \textbf{90.5}\\
  \bottomrule
  \end{tabular}}}%
  \hfill
  \subtable[MIL model][c]{\label{tab:abl_mil}%
  {\setlength{\tabcolsep}{1.5pt}\setlength{\aboverulesep}{0pt}\setlength{\belowrulesep}{0pt}%
  \begin{tabular}{l|c|cccc}
  \toprule
  MIL setting & Mean & Mit. & NG & TP53 & PR\\
  \midrule
  w/o gates & 71.4 & 55.3 & 66.6 & 76.6 & 86.9\\
  \midrule
  $\lambda=\mu=0$ & 69.6 & 54.4 & 69.5 & 74.8 & 79.9\\
  $\lambda=\mu=0.3$ & 70.5 & 56.8 & 67.2 & 75.7 & 82.2\\
  $\lambda=2$, $\mu=1$ & 74.0 & \textbf{62.6} & 72.2 & 77.2 & 84.2\\
  $\lambda=5$, $\mu=1$ & 75.3 & 60.1 & \textbf{73.7} & 79.6 & 87.7\\
  \midrule
  dropout 0 & 74.6 & 57.2 & 73.0 & 78.3 & 89.8\\
  dropout 0.7 & 74.5 & 58.5 & 71.2 & 80.0 & 88.1\\
  \midrule
  \method{} & \textbf{76.9} & \textbf{62.6} & 71.8 & \textbf{82.8} & \textbf{90.5}\\
  \bottomrule
  \end{tabular}}}%
  }
\end{table}
\paragraph{Pretraining Ablations.}
\tableref{tab:abl_pretrain} removes one pretraining component at a time, with the MIL model fixed.
Every removal lowers the mean F1 score, and the anchor term matters most.
Without it, the score falls by 7.2\% and every task declines, even below the model without any local objectives (73.4).
Cross-stain objectives rely on the anchor to keep the fused \HE{} tokens close to the CONCH morphology, and otherwise overwrite it.
The other components add 1.5--2.3\% each and complement one another.
Neighborhood distillation mainly lifts the status tasks, PR status by 7.4\%, fitting the PGR slides seen in pretraining, while the grading tasks, relying more on \HE{} morphology, do not benefit.
The GOT registration prior and masked stain prediction instead mainly improve the mitotic score, by matching \HE{} patches to co-located Ki-67 patches and by training the fused tokens to stay informative with fewer stains, as in \dataset{}.
Without the prior, our GOT term reduces to plain GOT, depicting the benefit of correspondence guidance, although it varies most across seeds.
Overall, the anchor grounds the pretrained tokens in the foundation-model features, and each correspondence-guided objective adds task-specific information.
\paragraph{Downstream Ablations.}
\tableref{tab:abl_mil} changes one part of the MIL model at a time, with the final encoder fixed.
Self-distillation matters most, as removing it costs 7.3\% in mean F1 and the weak weights recover little of that.
Strong teacher signals regularize the student but favor different tasks, as a weight of 2 suits the mitotic score and a weight of 5 the status tasks, which our task-specific weights combine.
The stain gates let each task choose its source of evidence: they give the IHC streams a large share of the weight for the grading tasks but little for TP53 and PR status, and removing them lowers every task. Lastly, stain dropout mainly protects the grading tasks that draw on IHC, mostly the mitotic score, and a rate of 0.5 balances grading and status tasks.
\paragraph{Transfer Ablations.}
\begin{table}[t]
\floatconts
  {tab:transfer}%
  {\caption{Transfer ablations on the test split (macro F1\%, mean over three seeds). (a) Our MIL with other encoders. (b) Multi-stain MIL with CONCH features or ours.}}
  {%
  \subtable[Other encoders in our MIL model][c]{\label{tab:transfer_enc}%
  {\setlength{\tabcolsep}{2pt}\setlength{\aboverulesep}{0pt}\setlength{\belowrulesep}{0pt}%
  \begin{tabular}{l|c|cccc}
  \toprule
  Features & Mean & Mit. & NG & TP53 & PR\\
  \midrule
  CONCH & 72.0 & 54.2 & 69.3 & 82.2 & 82.1\\
  UNI2-h & 70.4 & 55.0 & 66.2 & 80.7 & 79.7\\
  Virchow2 & 70.3 & 56.4 & 67.5 & 81.5 & 75.8\\
  Phikon-v2 & 72.0 & 57.1 & 67.1 & 82.6 & 81.4\\
  MADELEINE & 53.2 & 31.5 & 54.7 & 65.1 & 61.7\\
  \midrule
  Ours & \textbf{76.9} & \textbf{62.6} & \textbf{71.8} & \textbf{82.8} & \textbf{90.5}\\
  \bottomrule
  \end{tabular}}}%
  \hfill
  \subtable[Our features in other MIL models][c]{\label{tab:transfer_mil}%
  {\setlength{\tabcolsep}{2pt}\setlength{\aboverulesep}{0pt}\setlength{\belowrulesep}{0pt}%
  \begin{tabular}{l|c|cccc}
  \toprule
  Features & Mean & Mit. & NG & TP53 & PR\\
  \midrule
  \multicolumn{6}{l}{\textit{MUSTANG}}\\
  CONCH & 70.1 & 47.4 & 68.2 & 80.4 & 84.3\\
  \underline{Ours} & 70.3 & 49.3 & 64.0 & 81.0 & 86.7\\
  \midrule
  \multicolumn{6}{l}{\textit{BioX-CPath}}\\
  CONCH & 68.6 & 46.2 & 67.8 & 76.2 & 84.1\\
  \underline{Ours} & 71.1 & 51.3 & 71.7 & 80.4 & 81.0\\
  \midrule
  \method{} & \textbf{76.9} & \textbf{62.6} & \textbf{71.8} & \textbf{82.8} & \textbf{90.5}\\
  \bottomrule
  \end{tabular}}}%
  }
\end{table}
Exchanging features between MIL models (\tableref{tab:transfer}) separates the roles of our encoder and MIL model.
With CONCH features, our MIL model loses 4.9\%, mainly in mitotic score and PR status, but still surpasses MUSTANG and BioX-CPath.
Other encoders stay close to their \HE{}-only scores in \tableref{tab:main}, so IHC slides add little when encoded generically, and MADELEINE tokens collapse (53.2), possibly as they are aligned without registration.
Conversely, our features lift BioX-CPath by 2.5\% and leave MUSTANG unchanged, as both treat IHC tokens as graph nodes rather than registered neighborhoods.
The full gain of \method{} thus requires both our encoder and MIL model.

\section{Conclusion}
\label{sec:conclusion}
We introduce \dataset{}, a breast cancer dataset of registered \HE{}, Ki-67 and p53 WSIs with morphological and molecular labels, and \method{}, which uses correspondences to pretrain a multi-stain JEPA encoder and to let \HE{} patches attend to IHC neighborhoods at inference.
\method{} outperforms \HE{} foundation models and existing multi-stain methods on all four tasks, as IHC helps grading most but also improves molecular tasks and shifts the evidence toward IHC-positive tissue.
However, since \method{} reads IHC only through registered \HE{} neighborhoods, it may be affected by registration errors and by misleading \HE{} appearance in challenging cases.
Our contributions enable extensions to further cohorts, stains, tasks, and analyses of where and how reliably IHC relates to \HE{} morphology for clinical applications and research questions.
Such analyses may yield new pathological insights and bring models closer to reading cases with multiple stains as pathologists do.

\midlacknowledgments{
\setlength{\emergencystretch}{3em}%
The work described in this paper was conducted in the framework of the Graduate School 2543/2 "Intraoperative Multi-Sensory Tissue Differentiation in Oncology" (project ID 40947457) funded by the German Research Foundation (DFG - Deutsche Forschungsgemeinschaft). This work has been supported by the Deutsche Forschungsgemeinschaft (DFG) – EXC number 2064/1 – Project number 390727645 and SFB 1233, TP 2, Project number 276693517. The authors thank International Max Planck Research School for Intelligent Systems (IMPRS-IS) for supporting M. Hosseinzadeh and V. Bundele.}





\bibliography{refs}
\newpage
\appendix \section{Details of \dataset{}}
\label{app:data}

This section complements \sectionref{sec:dataset} with the structure of the labels, the size of the specimens, and the quality of the registration and of the correspondence index.

\paragraph{Label structure.}
Of the 155 patients, 110 have tumors that are hormone receptor-positive and HER2-negative, 21 have HER2-positive and 24 triple-negative tumors, which contribute 173, 35 and 45 specimens, respectively.
We further report the correlation of the four targets in our data (\tableref{tab:label_assoc}).
The TP53 mutation rate grows from 16\% at mitotic score 1 to 50\% at score 2 and 72\% at score 3, and it is 74\% among PR-negative but 26\% among PR-positive specimens.
PR-negative tumors also have higher grades, as 44\% of them have mitotic score 3, compared with 17\% of the PR-positive tumors.
The biopsy and the resection of a patient carry similar labels for 96 of the 98 patients with both specimens, and in the two exceptions the resection has the higher mitotic score.
The two specimens of a patient are therefore not independent samples, which is why we split the data at the patient level.
\figureref{fig:app_labels} shows that the three splits have similar label distributions.
\begin{table}[htbp]
\floatconts
  {tab:label_assoc}%
  {\caption{Label co-occurrence in \dataset{}. Each row selects the specimens with one label value, and the other columns give the number of these specimens per value of each remaining label: mitotic score 1/2/3, nuclear grade 2/3, TP53 wild-type/mutated (wt/mut) and PR negative/positive ($-$/$+$).}}%
  {
  \begin{tabular}{lccccc}
  \toprule
  & & \bfseries Mitotic & \bfseries Nucl.\ grade & \bfseries TP53 & \bfseries PR\\
  \bfseries Label value & \bfseries Specimens & 1/2/3 & 2/3 & wt/mut & $-$/$+$\\
  \midrule
  Mitotic score 1 & 110 & -- & 68/42 & 92/18 & 19/91\\
  Mitotic score 2 & 78 & -- & 24/54 & 39/39 & 26/52\\
  Mitotic score 3 & 65 & -- & 11/54 & 18/47 & 36/29\\
  \midrule
  Nuclear grade 2 & 103 & 68/24/11 & -- & 79/24 & 15/88\\
  Nuclear grade 3 & 150 & 42/54/54 & -- & 70/80 & 66/84\\
  \midrule
  TP53 wild-type & 149 & 92/39/18 & 79/70 & -- & 21/128\\
  TP53 mutated & 104 & 18/39/47 & 24/80 & -- & 60/44\\
  \midrule
  PR negative & 81 & 19/26/36 & 15/66 & 21/60 & --\\
  PR positive & 172 & 91/52/29 & 88/84 & 128/44 & --\\
  \midrule
  All & 253 & 110/78/65 & 103/150 & 149/104 & 81/172\\
  \bottomrule
  \end{tabular}}
\end{table}

\begin{figure}[t]
\floatconts
  {fig:app_labels}
  {\caption{Labels of the 253 specimens of \dataset{}, one column per specimen, grouped by data split. Within a split, patients are sorted by their labels, and the biopsy and resection of a patient are adjacent. The top track gives the tissue area covered by \HE{} patches.}}
  {\includegraphics[width=\linewidth]{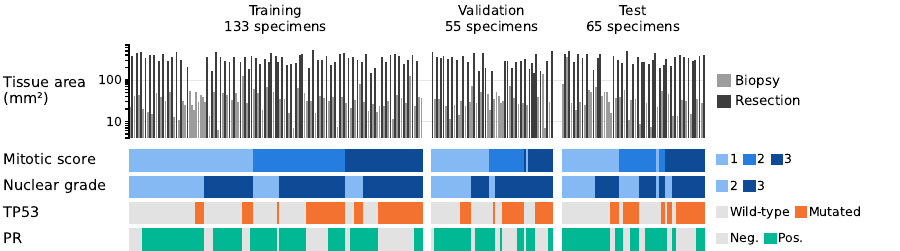}}
\end{figure}
\paragraph{Tissue and patches.}
Specimen sizes differ by an order of magnitude between the two specimen types.
The \HE{} patches of a biopsy cover a median tissue area of 31.6\,mm$^2$ (interquartile range 23.2 to 43.3\,mm$^2$), whereas those of a resection cover 329.1\,mm$^2$ (269.5 to 396.6\,mm$^2$).
Resections thus contribute 88.7\% of all \HE{} patches, although they make up 48\% of the specimens.

\paragraph{Scanners.}
The scanners used for collecting the WSIs as TIFF files are Hamamatsu NanoZoomer 2.0-HT and Philips SG300.
All three slides of a specimen come from the same scanner, and every data split contains specimens from both scanners.

\paragraph{Registration.}
For all 253 specimens, VALIS gives the median distance between matched image features after registration.
Over the 506 registrations of an IHC slide to its \HE{} slide, this distance falls from 78.5\,\textmu m after the rigid step to 64.5\,\textmu m after the non-rigid step (interquartile range 47.7 to 84.1\,\textmu m), which is a quarter of the 256\,\textmu m patch.
For 89.3\% of the registrations, it stays below half a patch.
Errors of up to three patches still fall inside the $7{\times}7$ neighborhood of the correspondence index.
The dataset still includes a few alignments with larger alignment errors, exceeding this reach for 21 registrations.

\paragraph{Correspondence index.}
\figureref{fig:app_gallery} shows registered fields together with the stored neighborhoods.
For 91.3\% of the \HE{} patches with a Ki-67 anchor and 89.7\% of those with a p53 anchor, the IHC anchor occupies the same position as the \HE{} patch, and the remaining anchors lie one to three strides away.
Neighborhood sizes depend on the specimen type (\figureref{fig:app_corrmap}).
Inside a resection, most \HE{} patches see the full $7{\times}7$ grid, which holds for 56.9\% of the resection patches with an anchor.
Biopsy cores are often narrower than seven patches, so the median biopsy neighborhood holds 34 patches and only 7.3\% are complete.
About 3\% of the \HE{} patches have no anchor within three strides, for example where the IHC section lacks tissue that is present in the \HE{} section.
\tableref{tab:corr} gives the per-specimen averages.

\paragraph{Stain patterns.}
Ki-67 marks proliferating nuclei and separates the low Ki-67 index in \figureref{fig:app_gallery}(a) from the high indices in (b) to (d).
For p53, \citet{armbruster2024aberrant} distinguish a wild-type pattern from aberrant patterns that predict a TP53 mutation in breast carcinoma of no special type with a sensitivity of 96\% and a specificity of 100\%.
Wild-type tumors show a variable number of positive nuclei with heterogeneous intensity (a).
Mutated tumors show either overexpression, a strong and homogeneous staining of all tumor nuclei (b), or a complete absence of staining in tumor nuclei, with stained non-tumor cells as an internal control (c, d).
Overexpression mostly reflects missense mutations and complete absence truncating ones, so both strong and absent staining indicate a mutation, and the p53 intensity alone does not separate mutated from wild-type tumors.

\begin{figure}[t]
\floatconts
  {fig:app_gallery}
  {\caption{Registered stain patterns and the stored correspondence index. Left: a field of $9{\times}9$ patches around one \HE{} patch (yellow), with its Ki-67 and p53 neighborhoods (white), their anchors (yellow) and their sizes. Right: the \HE{} patch and its two anchors. (a) Few proliferating nuclei and wild-type p53 staining. (b) p53 overexpression. (c) Null p53 pattern. (d) Biopsy of the patient in (c), whose narrow core truncates the neighborhoods.}}
  {\includegraphics[width=\linewidth]{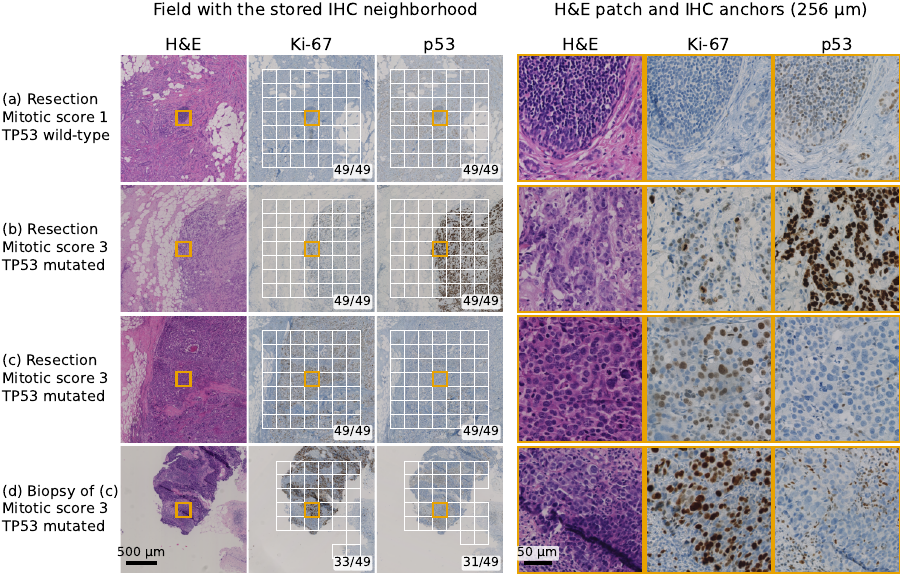}}
\end{figure}

\begin{figure}[t]
\floatconts
  {fig:app_corrmap}
  {\caption{Correspondence index at specimen scale. (a, b) All \HE{} patches of the resection and the biopsy shown in \figureref{fig:app_gallery}(c, d), colored by the size of their Ki-67 neighborhood. Orange patches have no anchor. (c) Ki-67 neighborhood sizes over all \HE{} patches of \dataset{}.}}
  {\includegraphics[width=\linewidth]{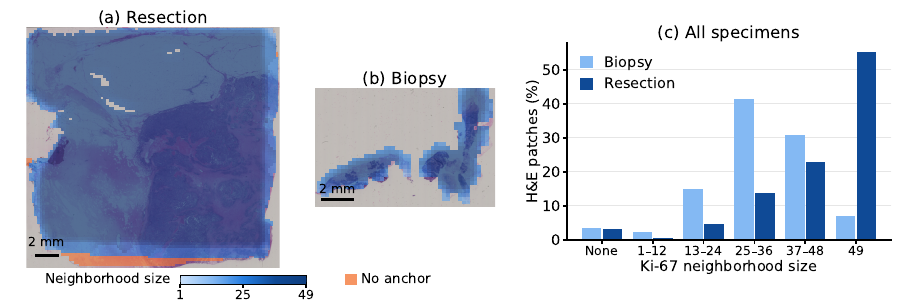}}
\end{figure}

\begin{table}[t]
\floatconts
  {tab:corr}%
  {\caption{Correspondence statistics of \dataset{}. Coverage is the share of \HE{} patches with an anchor in the respective stain, averaged over specimens. Neighborhood sizes are averaged over patches with an anchor. }}%
  {\setlength{\tabcolsep}{5.5pt}%
  \begin{tabular}{lrrrrrrr}
  \toprule
  & & \bfseries \HE{} patches & \multicolumn{3}{c}{\bfseries Coverage (\%)} & \multicolumn{2}{c}{\bfseries Neighborhood size}\\
  \cmidrule(lr){4-6}\cmidrule(lr){7-8}
  & \bfseries Specimens & \bfseries (median) & Ki-67 & p53 & Both & Ki-67 & p53\\
  \midrule
  Biopsies & 132 & 482 & 96.5 & 97.2 & 95.5 & 31.2 & 31.2\\
  Resections & 121 & 5,022 & 96.4 & 95.5 & 93.9 & 43.2 & 42.7\\
  All & 253 & 1,211 & 96.5 & 96.4 & 94.8 & 37.0 & 36.7\\
  \bottomrule
  \end{tabular}}
\end{table}

\section{Implementation Details}
\label{app:impl}

\paragraph{Pretraining.}
The projector $P$ is a three-layer MLP with widths 512, 512 and 2048, each followed by layer normalization, GELU and dropout 0.1, and a linear map to 128 dimensions; the stain embeddings $\mathbf{e}_s$ have 32 dimensions.
All attention blocks of the encoder use pre-normalization, four heads of dimension 32 and dropout 0.1, and the encoder has 2.3M parameters.
The predictors $\psi_d$ are two-layer MLPs with 128 hidden units.
All loss terms have weight one; $\mathcal{L}_{\mathrm{KL}}$ is computed on 512 positions per stain sampled from the batch, and the registration prior of $\mathcal{L}_{\mathrm{GOT}}$ uses $\sigma$ equal to three patch widths.
In addition to masked stain prediction, each IHC stain of a case is dropped with probability 0.5 and treated as missing, with at least one IHC stain kept.
We train for 120 epochs on two GPUs with 8 cases per GPU, so that the InfoNCE loss contrasts the cases on each GPU, and accumulate gradients over four steps, which gives 64 cases per update.
We use AdamW with a weight decay of $10^{-4}$ and bfloat16 mixed precision; the learning rate rises linearly to $2.9\times10^{-5}$ over the first six epochs and then decays along a cosine schedule to $2.5\times10^{-5}$.
Pretraining is done on two NVIDIA RTX 4090 GPUs, and we use the encoder after the last epoch, without any selection on \dataset{}.

\paragraph{MIL.}
The MIL model reads the frozen 128-dimensional tokens of the pretrained encoder.
Its cross-stain attention has two blocks per IHC stain, each with two heads of dimension 32.
The Perceiver has 256 latents of dimension 128, one cross-attention layer with a single head of dimension 512, and two latent self-attention layers with two heads of dimension 16, with dropout 0.2 in the attention and feed-forward layers; the model has 2.95M parameters.
We train with one specimen per step and accumulate gradients over two specimens, using Lookahead RAdam with a learning rate of $2\times10^{-4}$, raised 100-fold for the stain gates, a weight decay of $10^{-5}$, cosine annealing over the 50 epochs, gradient clipping at norm 1 and float16 mixed precision.
The focal loss uses $\gamma=2$, and all four tasks have equal weight.
The \HE{}-only baselines use the same Perceiver, optimizer, schedule and loss settings.
\section{Accuracy on the Test Split}
\label{app:accuracy}
Due to the page limit of the main paper, \tableref{tab:main} reports only macro F1 and recall; likewise, \tableref{tab:acc} gives the accuracy of the same models, where \method{} again ranks first on every task.

\begin{table}[htbp]
\floatconts
  {tab:acc}%
  {\caption{Accuracy on the \dataset{} test split in \%, averaged over three seeds, for the models of \tableref{tab:main}. The best and second best values per column are in bold and underlined respectively.}}%
  {\setlength{\aboverulesep}{0pt}\setlength{\belowrulesep}{0pt}%
  \begin{tabular}{l|c|cccc}
  \toprule
  Method & Mean & Mitotic Score & Nuclear Grade & TP53 Status & PR Status\\
  \midrule
  \multicolumn{6}{l}{\textit{Foundation models (\HE{} only)}}\\
  CONCH & 72.8 & 56.4 & 68.2 & \underline{82.1} & 84.6\\
  UNI2-h & 73.6 & \underline{59.5} & 69.2 & 76.9 & \underline{88.7}\\
  Virchow2 & \underline{73.8} & \underline{59.5} & \underline{69.7} & \underline{82.1} & 84.1\\
  Phikon-v2 & 71.7 & 57.4 & 62.6 & 81.0 & 85.6\\
  TITAN & 72.2 & 57.4 & 68.7 & 79.5 & 83.1\\
  \midrule
  \multicolumn{6}{l}{\textit{Multi-stain pretraining (\HE{} only)}}\\
  MADELEINE & 66.8 & 52.8 & 60.0 & 72.3 & 82.1\\
  CSCL & 68.3 & 46.7 & 67.7 & 76.9 & 82.1\\
  \midrule
  \multicolumn{6}{l}{\textit{Multi-stain MIL (\HE{}, Ki-67 and p53)}}\\
  MUSTANG & 72.7 & 53.3 & 69.2 & 81.0 & 87.2\\
  BioX-CPath & 72.1 & 54.9 & 69.2 & 77.4 & 86.7\\
  \midrule
  \method{} (ours) & \textbf{78.2} & \textbf{64.6} & \textbf{71.8} & \textbf{84.1} & \textbf{92.3}\\
  \bottomrule
  \end{tabular}}
\end{table}
\section{Distillation Settings of the Baselines}
\label{app:distill_baselines}
This appendix examines whether the comparison in \tableref{tab:main} depends on the distillation weights, which are used for \method{} and applied to all DQMIL-based models.
All other settings and the checkpoint selection are those of \tableref{tab:main}, and all results refer to the test split and the three seeds of the main experiments.

\begin{table}[htbp]
\floatconts
  {tab:distill_baselines}%
  {\caption{Distillation settings of the \HE{}-only baselines and of \method{} on the \dataset{} test split (macro F1 in \%, mean over three seeds, $\pm$ std for the mean). Rows give $\lambda$ and $\mu$: $0.3, 0.3$ is the DQMIL default, and $\lambda_\kappa\in\{2,5\}$, the last row of each model, is the per-task setting of \tableref{tab:main}. Best per column in bold, second best underlined.}}%
    {\setlength{\tabcolsep}{3pt}\setlength{\aboverulesep}{0pt}\setlength{\belowrulesep}{0pt}%

  \begin{tabular}[t]{l|c|cccc}
  \toprule
  $\lambda$, $\mu$ & Mean & Mit. & NG & TP53 & PR\\
  \midrule
  \multicolumn{6}{l}{\textit{CONCH}}\\
  0, 0 & 68.5\,$\pm$1.9 & 51.9 & 65.6 & 79.4 & 76.9\\
  0.3, 0.3 & 66.6\,$\pm$2.9 & 51.9 & 64.8 & 75.0 & 74.8\\
  2, 1 & 70.8\,$\pm$1.9 & 51.4 & 66.4 & 80.7 & 84.6\\
  5, 1 & 72.5\,$\pm$1.3 & 53.1 & 68.2 & 82.0 & 86.5\\
  $\lambda_\kappa$, 1 & 71.1\,$\pm$1.1 & 53.4 & 67.8 & 81.0 & 82.1\\
  \midrule
  \multicolumn{6}{l}{\textit{UNI2-h}}\\
  0, 0 & 72.0\,$\pm$1.1 & 59.4 & 70.8 & 82.2 & 75.8\\
  0.3, 0.3 & 71.3\,$\pm$1.5 & 56.9 & 70.2 & 79.1 & 79.1\\
  2, 1 & 73.2\,$\pm$1.1 & 56.6 & \underline{72.6} & 79.9 & 83.6\\
  5, 1 & 72.1\,$\pm$1.1 & 57.0 & 68.9 & 78.6 & 84.1\\
  $\lambda_\kappa$, 1 & 71.5\,$\pm$1.2 & 55.9 & 68.0 & 76.1 & 86.2\\
  \midrule
  \multicolumn{6}{l}{\textit{Virchow2}}\\
  0, 0 & 68.7\,$\pm$2.3 & 53.8 & 68.7 & 73.0 & 79.2\\
  0.3, 0.3 & 68.5\,$\pm$1.8 & 54.9 & 61.3 & 75.8 & 81.9\\
  2, 1 & 73.4\,$\pm$1.8 & 57.5 & 69.8 & 80.5 & 85.8\\
  5, 1 & 72.9\,$\pm$1.7 & 58.6 & 65.6 & 81.6 & 85.8\\
  $\lambda_\kappa$, 1 & 72.1\,$\pm$2.3 & 55.9 & 69.3 & 81.3 & 81.9\\
  \midrule
  \multicolumn{6}{l}{\textit{Phikon-v2}}\\
  0, 0 & 66.5\,$\pm$0.4 & 54.1 & 59.1 & 76.9 & 75.9\\
  0.3, 0.3 & 68.3\,$\pm$2.0 & 53.0 & 60.5 & 80.0 & 79.5\\
  2, 1 & 70.4\,$\pm$0.7 & 52.8 & 63.3 & 82.1 & 83.6\\
  5, 1 & 71.9\,$\pm$1.9 & 57.7 & 64.6 & \textbf{83.2} & 81.9\\
  $\lambda_\kappa$, 1 & 69.6\,$\pm$1.1 & 53.7 & 62.1 & 80.1 & 82.6\\
  \bottomrule
  \end{tabular}
  \hfill
  \begin{tabular}[t]{l|c|cccc}
  \toprule
  $\lambda$, $\mu$ & Mean & Mit. & NG & TP53 & PR\\
  \midrule
  \multicolumn{6}{l}{\textit{TITAN}}\\
  0, 0 & 65.1\,$\pm$1.7 & 55.8 & 61.9 & 73.3 & 69.5\\
  0.3, 0.3 & 66.8\,$\pm$2.9 & 52.9 & 63.2 & 77.3 & 73.8\\
  2, 1 & 66.2\,$\pm$1.8 & 54.4 & 65.2 & 76.2 & 69.0\\
  5, 1 & 69.7\,$\pm$1.2 & 56.4 & 64.7 & 78.0 & 79.6\\
  $\lambda_\kappa$, 1 & 69.5\,$\pm$0.1 & 52.5 & 67.3 & 78.7 & 79.3\\
  \midrule
  \multicolumn{6}{l}{\textit{MADELEINE}}\\
  0, 0 & 68.8\,$\pm$3.0 & 57.9 & 66.1 & 79.3 & 71.7\\
  0.3, 0.3 & 70.3\,$\pm$1.2 & 55.7 & 69.7 & 78.5 & 77.4\\
  2, 1 & 63.9\,$\pm$1.9 & 46.5 & 60.8 & 71.2 & 77.1\\
  5, 1 & 63.4\,$\pm$1.7 & 45.2 & 59.6 & 71.5 & 77.1\\
  $\lambda_\kappa$, 1 & 63.5\,$\pm$1.3 & 45.9 & 59.8 & 70.6 & 77.9\\
  \midrule
  \multicolumn{6}{l}{\textit{CSCL}}\\
  0, 0 & 67.1\,$\pm$2.5 & 48.0 & 65.3 & 77.4 & 77.8\\
  0.3, 0.3 & 64.2\,$\pm$4.0 & 41.1 & 62.8 & 76.8 & 76.2\\
  2, 1 & 67.0\,$\pm$1.2 & 43.7 & 66.1 & 74.6 & 83.6\\
  5, 1 & 65.1\,$\pm$1.6 & 40.5 & 63.8 & 75.2 & 80.8\\
  $\lambda_\kappa$, 1 & 65.7\,$\pm$1.0 & 40.3 & 67.7 & 75.8 & 79.2\\
  \midrule
  \multicolumn{6}{l}{\textit{\method{} (ours)}}\\
  0, 0 & 69.6\,$\pm$1.4 & 54.4 & 69.5 & 74.8 & 79.9\\
  0.3, 0.3 & 70.5\,$\pm$1.1 & 56.8 & 67.2 & 75.7 & 82.2\\
  2, 1 & 74.0\,$\pm$1.2 & \textbf{62.6} & 72.2 & 77.2 & 84.2\\
  5, 1 & \underline{75.3}\,$\pm$0.9 & \underline{60.1} & \textbf{73.7} & 79.6 & \underline{87.7}\\
  $\lambda_\kappa$, 1 & \textbf{76.9}\,$\pm$0.4 & \textbf{62.6} & 71.8 & \underline{82.8} & \textbf{90.5}\\
  \bottomrule
  \end{tabular}
  }
\end{table}
All DQMIL-based models in \tableref{tab:main} use the distillation weights of \method{} in \equationref{eq:mil_loss}: $\lambda_\kappa=2$ for the mitotic score and nuclear grade, $\lambda_\kappa=5$ for TP53 and PR status, and $\mu=1$.
\tableref{tab:distill_baselines} repeats the four ablation distillation settings of \tableref{tab:abl_mil} for the seven \HE{}-only baselines and lists the corresponding rows of \method{} for comparison.
MUSTANG and BioX-CPath have no distillation term, so their results in \tableref{tab:main} apply unchanged.

The preferred setting differs between the models.
$\lambda=5$ gives the highest mean F1 score for CONCH, Phikon-v2 and TITAN, $\lambda=2$ for UNI2-h and Virchow2, and the DQMIL default or no distillation for MADELEINE and CSCL.
Across the 35 baseline configurations, the highest mean F1 score is 73.4 (Virchow2 with $\lambda=2$, $\mu=1$), which is 3.5\% below the final \method{} model and also below \method{} with the same single weights (74.0 with $\lambda=2$ and 75.3 with $\lambda=5$).
\method{} stays ahead even when the setting is chosen on the test split for each model and each task separately, which favors the baselines: the best mean F1 score of such a selection is 75.1 (UNI2-h), against 77.4 for the same selection of \method{}.
On individual tasks, single baseline configurations exceed the final \method{} model on nuclear grade (72.6 against 71.8, UNI2-h with $\lambda=2$) and on TP53 status (83.2 against 82.8, Phikon-v2 with $\lambda=5$), although \method{} with $\lambda=5$ reaches 73.7 on nuclear grade.
On the mitotic score and PR status, no baseline configuration comes within three points of \method{} (at most 59.4 against 62.6 and 86.5 against 90.5).

Distillation matters more for \method{} than for the baselines.
Its mean F1 score rises by 7.3\% from no distillation to its best setting, compared with at most 5.4\% for a baseline (Phikon-v2).
As \method{} trains three token streams and their stain gates on 133 specimens, the regularization by the teacher likely matters more than for a single \HE{} stream.
The lead of \method{} in \tableref{tab:main} therefore does not come from distillation weights that disadvantage the baselines, but it does require strong distillation.
\newpage
\section{What the IHC Slides Contribute}
\label{app:qualitative}

This appendix examines what the IHC slides contribute to the predictions of \method{}.
We first analyze how each task draws on the Ki-67 and p53 slides and how the p53 slide shapes the TP53 evidence.
Finally, comparing \method{} with CONCH, whose features it starts from, we examine the specimens in which the IHC slides change the call and the highest-evidence patches.
All results refer to the test split and are averaged over three seeds, as in the main experiments.
\subsection{Stain Use per Task}
\label{app:stain_use}
\figureref{fig:stain_use} summarizes how strongly each task draws on the IHC slides.
The task-specific stain gates give the Ki-67 and p53 streams together about a third of the weight for the mitotic score and more than half for nuclear grade, but only 6\% for TP53 status and 5\% for PR status.
Removing one stain at inference shows the same split.
Without the Ki-67 slide, the F1 score falls by 6.7\% for the mitotic score and by 8.3\% for nuclear grade, whereas TP53 and PR status change by at most 2.1\%.
Removing the p53 slide costs at most 2.8 points on any task.
The grading tasks thus depend on the IHC slides, mostly on Ki-67, which marks proliferating cells.

A small gate weight does not mean that the molecular tasks ignore the IHC slides.
The gates weight only the correction $\mathbf{c}_{\kappa}$ in \sectionref{sec:method_mil}, whereas the fused tokens that form the Perceiver context combine all three stains for every task.
Removing a stain can therefore change individual calls and where the evidence lies even when the mean score barely changes.
\figureref{fig:pr_p53_reliance} shows this for PR status in a resection, which \method{} calls PR-positive consistently.
Removing the Ki-67 slide leaves the prediction unchanged in every run, whereas removing the p53 slide lowers the probability of PR positivity from 0.99 to 0.01 in Exp.~1 and to 0.60 in Exp.~2.
For TP53 status, the p53 slide shifts the evidence toward p53-positive tissue (\appendixref{app:tp53}), and for the mitotic score, the evidence added by Ki-67 lies on the most Ki-67-positive tumor patches (\figureref{fig:mitotic_stain_maps}).
The IHC slides thus shape where the evidence lies, beyond what the mean scores show.
\begin{figure}[t]
\floatconts
  {fig:stain_use}
  {\caption{Stain use of \method{} per task (test split, mean of three seeds). (a) Weights of the task-specific stain gates over the Ki-67, p53 and \HE{} self-attention streams. For TP53 and PR status, the combined IHC weight is given above the bar. (b) Change in the test F1 score when the Ki-67 or the p53 slide is removed at inference and the features are extracted again without it.}}
  {\includegraphics[width=\linewidth]{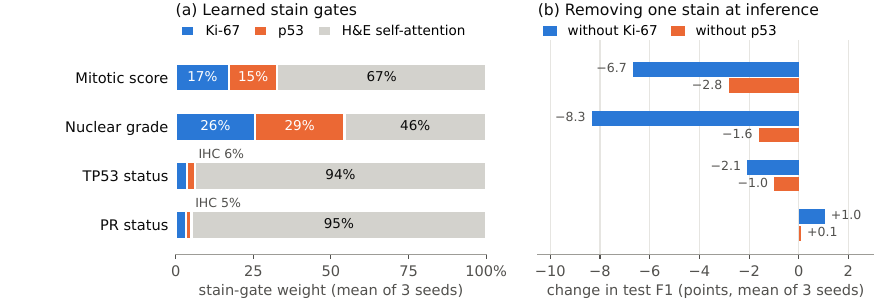}}
\end{figure}
\begin{figure}[t]
\floatconts
  {fig:pr_p53_reliance}
  {\caption{Reliance of the PR prediction on the p53 slide in one resection (PR-positive, test split). Left: thumbnails of the registered slides. Right: probability of PR positivity predicted by \method{} in each of the three training runs (Exp.~1--3, different seeds) with all stains and with the Ki-67 or the p53 slide removed at inference (features extracted again without that stain). The dashed line marks the decision threshold.}}
  {\includegraphics[width=\linewidth]{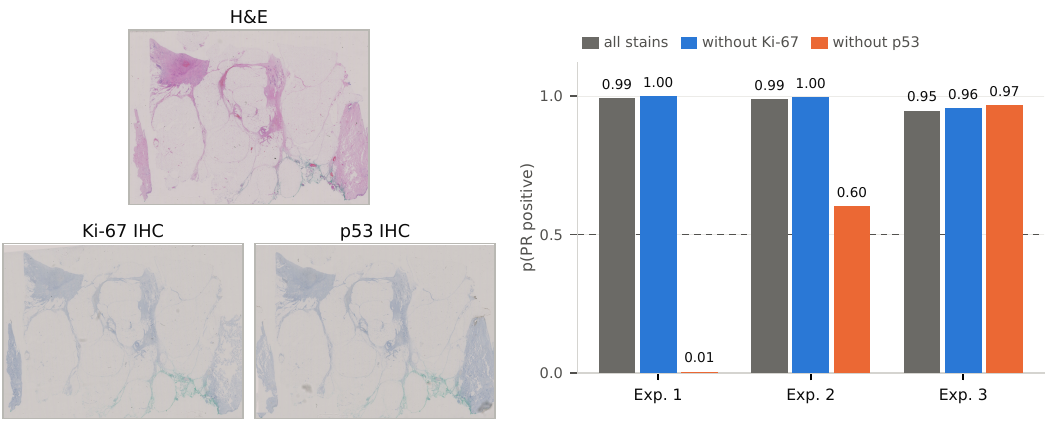}}
\end{figure}

\subsection{Evidence Maps}
\label{app:evidence}
The following subsections use evidence maps to analyze where in the slide the models find support for their calls.
An evidence map assigns each patch its contribution to the log-probability of the true class relative to the average patch of the slide: positive values mark patches that support the true class more than the average patch, and negative values less.
We take the contributions at the input of the MIL pooling, the last level at which each token belongs to one patch.
For each token, the gradient is multiplied by the token minus the mean token of the slide and summed over the feature dimensions (gradient times activation).
For \method{}, the map adds the contributions of the fused tokens of the Perceiver context and of the three stream outputs that are pooled into $\mathbf{c}_{\kappa}$.
For CONCH, the Perceiver context is the only input.
Each map is divided by the 99th percentile of its absolute values and averaged over the three seeds.

\subsection{Localization of TP53 Evidence}
\label{app:tp53}
\begin{figure}[t]
\floatconts
  {fig:tp53_sweep}
  {\caption{Separation of p53-positive patches by the TP53 evidence in the mutated test specimens. The AUROC with which the TP53 evidence separates p53-positive from other cellular patches is shown as a function of the share of DAB-positive pixels from which a patch counts as p53-positive (14 specimens with at least eight p53-positive patches at every cutoff). For the removed p53 slide, the features are extracted again without it. Each specimen enters with the mean of the three seeds; lines show the mean over specimens and shading $\pm1$ standard error.}}
  {\includegraphics[width=0.65\linewidth]{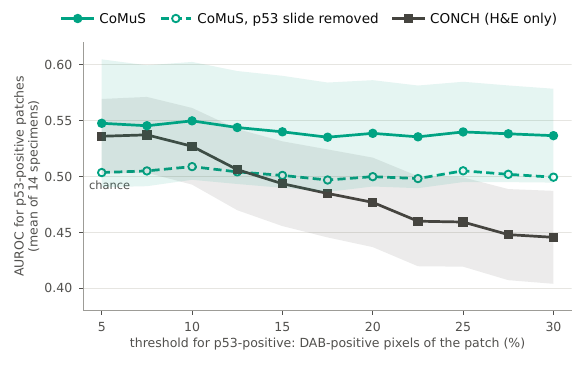}}
\end{figure}
\method{} and the \HE{}-only CONCH model reach close TP53 F1 scores (82.8 and 81.0, \tableref{tab:main}), so we ask whether their predictions rely on the same tissue.
TP53 mutations often lead to an accumulation of p53 in the tumor cells~\cite{armbruster2024aberrant}, so the registered p53 slide indicates where evidence for a mutation is expected.
For each patch, we measure how strongly it pushes the prediction toward a mutation with the evidence of \appendixref{app:evidence}, computed for the log-odds of a mutation instead of the true class.
We evaluate 17 mutated test specimens with a reliable registration and a p53-positive area of at least eight patches, and we compare only cellular patches, in which nuclei cover at least 10\% of the \HE{} pixels.
The other 11 mutated test specimens show almost no p53-positive tissue (at most 1.4\% of their patches), consistent with the complete absence of staining that TP53 mutations can cause instead of overexpression (\appendixref{app:data}).
For these specimens, there is no p53-positive area to localize, so this analysis cannot assess how the p53 slide contributes to their calls.
The AUROC of the evidence measures how well it separates p53-positive from the other cellular patches of a specimen, where 0.5 is chance.
Since any cutoff for p53 positivity is arbitrary, \figureref{fig:tp53_sweep} varies the share of DAB-positive pixels from which a patch counts as p53-positive.

All three curves stay close to chance (AUROC 0.45 to 0.55), so neither model concentrates its TP53 evidence on p53-positive tissue.
This fits a mutation call that relies mainly on \HE{} morphology: removing the p53 slide lowers the TP53 F1 score by only one point (\figureref{fig:stain_use}), in line with the strong link between TP53 mutation and high grade (\appendixref{app:data}).
Moreover, p53-positive tissue alone cannot identify a mutation, as the other 11 mutated specimens show.
Still, the evidence of \method{} separates p53-positive patches slightly better than chance at every cutoff, with an AUROC of about 0.54, and removing the p53 slide at inference lowers this separation to chance, with a decrease in 11 to 13 of the 14 specimens at every cutoff.
CONCH behaves differently on strongly stained tissue.
Its AUROC drops from 0.54 to 0.45 as the cutoff rises and lies below chance in 10 of the 14 specimens at a cutoff of 30\%, so that strongly stained patches receive less of its evidence than the other cellular patches.
This is expected if p53 accumulation has no consistent appearance on \HE{}: an \HE{}-only model can then reach strongly stained tissue only through correlated morphology, whereas the registered p53 slide marks it for \method{} directly.
\method{} thus draws its TP53 evidence toward strongly p53-stained tissue, which the \HE{}-only model tends to avoid, although the difference between the two models is not significant per specimen (\method{} is higher in 10 of 14 specimens at a cutoff of 30\%).
\figureref{fig:tp53_localization} shows two specimens in which the evidence of \method{} covers the p53-positive area more completely than that of CONCH.
\begin{figure}[t]
\floatconts
  {fig:tp53_localization}
  {\caption{TP53 evidence of CONCH and \method{} (gradient times activation, mean over three seeds) in two selected mutated specimens that both models classify correctly. The black outline marks the p53-positive area, detected automatically from the DAB staining of the p53 slide. AUROC measures how well the evidence separates p53-positive from other cellular patches (0.5 is chance). \figureref{fig:tp53_sweep} compares both models over all evaluated specimens.}}
  {\includegraphics[width=\linewidth]{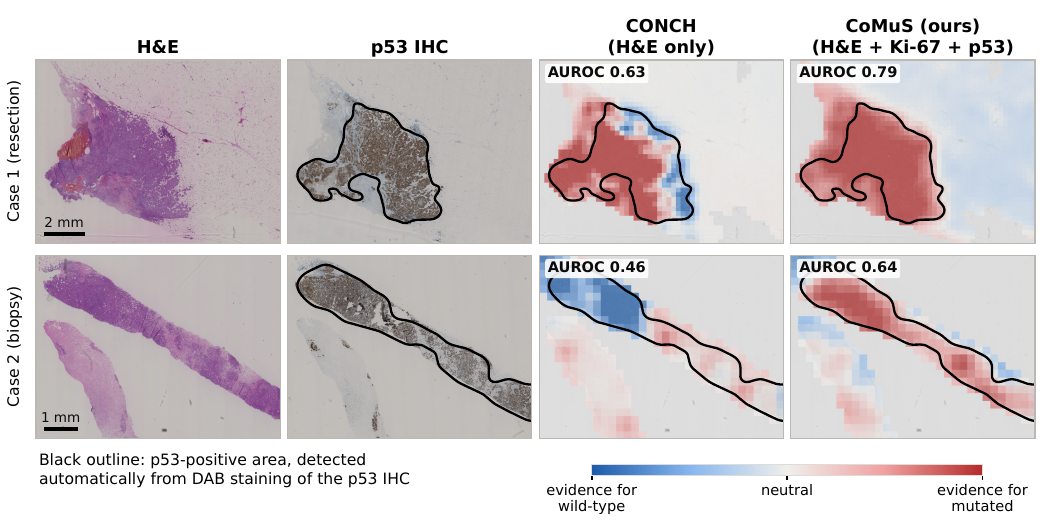}}
\end{figure}

\subsection{Specimens in Which the IHC Slides Change the Call}
\label{app:ihc_cases}
\begin{figure}[t]
\floatconts
  {fig:ihc_cases}
  {\caption{Resections in which adding the IHC changes the call, compared with the \HE{}-only CONCH model of \tableref{tab:main}. Rows 1--3: the three gains with the largest raise in the probability of the true class; row 4: the largest loss. From left: \HE{}, Ki-67 and p53 slides, evidence of both models for the true class (\appendixref{app:evidence}; mean of three seeds, smoothed over one patch, color scale clipped at the 95th percentile), and the probability of the true class per seed (red: wrong call). Each map is scaled to its own range, so mostly gray maps reflect evidence concentrated on a few patches rather than weaker evidence.}}
  {\includegraphics[width=\linewidth]{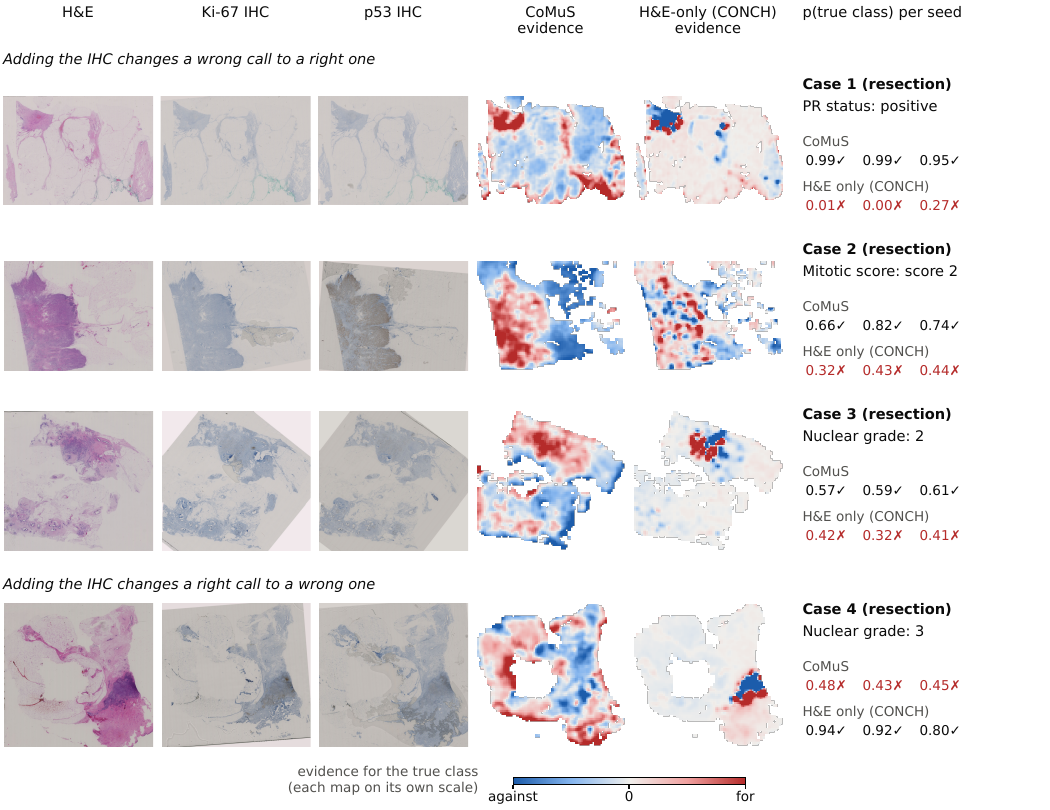}}
\end{figure}
Since \method{} starts from CONCH features, comparing its calls with those of the \HE{}-only CONCH model shows where adding the registered IHC slides changes the outcome.
We compare both models over all 260 specimen--task pairs of the test split.
A pair counts as a gain if \method{} is correct in all three seeds and CONCH is wrong in at least two, and as a loss in the reverse case.
There are 16 gains spread over all four tasks and 6 losses, 4 of which concern nuclear grade.

\figureref{fig:ihc_cases} shows the three resections with the largest gain in the probability of the true class and the resection with the largest loss.
The resection of Case 1, whose PR call depends on the p53 slide (\figureref{fig:pr_p53_reliance}), is called PR-positive with a probability of 0.95 to 0.99 by \method{} but of at most 0.27 by CONCH.
The loss shown is the resection of Case 4 for nuclear grade, where \method{} stays close to the decision boundary with a probability of the true class between 0.43 and 0.48.
Overall, in all gains and losses, the evidence of \method{} extends over larger tissue regions, whereas CONCH relies on a few small regions.
This spread may arise because each fused token also draws on the registered IHC neighborhoods of its patch, so that the information for a call is shared by more tokens rather than carried by a few single patches, whereas a CONCH token encodes its patch alone, with no access to the surrounding tissue.
This broader context comes with correct calls in the gains but can also mislead in some cases: in Case 4, large regions provide evidence against nuclear grade 3 and keep \method{} just below the decision boundary, whereas CONCH reaches a confident call from a few regions.

\subsection{Highest-Evidence Patches}
\label{app:tile_gallery}

Since the evidence of \method{} spreads over larger tissue regions (\appendixref{app:ihc_cases}), we check whether its strongest evidence still lies on tumor that is visible on \HE{} and marked by the IHC stains.
\figureref{fig:tile_gallery} shows the two highest-evidence patches of \method{} and of CONCH at full resolution, together with the registered IHC patch.
It covers a resection with mitotic score 3 and one with nuclear grade 3, both shown with Ki-67, and two TP53-mutant resections with p53 overexpression, shown with p53.
All four specimens are called correctly by both models in at least two seeds.
No IHC stain marks nuclear grade directly, so its Ki-67 patch is shown for reference; Ki-67 is the slide whose removal lowers the F1 score of this task most (\appendixref{app:stain_use}).
The patches are taken from the tissue interior, away from the tissue border and the edges of the IHC scans, and are not adjacent to each other.
We measure the IHC positivity of a patch as the share of DAB-positive pixels among the nuclear pixels of the registered IHC patch after color deconvolution.
We report it together with its percentile within the slide.

In the resection of Case 1, the patches of both models lie on Ki-67-positive tumor.
In the resection of Case 2, the patches of both models lie on tumor with scattered Ki-67-positive nuclei, at similar within-slide percentiles (61 to 72).
In both TP53 resections, the patches of \method{} are more strongly p53-positive than those of CONCH.
Over all test resections that both models call correctly in at least two seeds, eight for the mitotic score and seven for TP53 status, the 0.25\% of patches with the highest evidence lie on strongly IHC-positive tissue for both models.
Their median within-slide percentile is 86 for \method{} and 85 for CONCH for Ki-67, and 91 and 88 for p53. Because both models must be correct, this comparison excludes by design the specimens in which adding the IHC slides changes the call (16 gains against 6 losses, \appendixref{app:ihc_cases}); it only asks where the two models place their evidence when they agree.
Both models thus find the same IHC-positive tumor regions on \HE{}, but only \method{} also draws on and gains from the registered IHC slides, and for the grading tasks it relies on them: removing the Ki-67 slide lowers its F1 score by 6.7\% for the mitotic score and by 8.3 for nuclear grade (\appendixref{app:stain_use}).
For TP53 status, the slightly higher percentile of \method{} is in line with its evidence following p53-positive tissue (\appendixref{app:tp53}).
\method{} thus keeps its highest evidence on the tumor regions that the IHC stains mark, while the IHC slides mainly change how the remaining evidence is spread over the tissue in overexpression(\appendixref{app:tp53}).
Overall, \method{} improves on CONCH (\tableref{tab:main}) and draws on the IHC slides for its calls (\appendixref{app:stain_use}), while its strongest evidence still lies on tumor that is visible on \HE{} and marked by the IHC stains.
\begin{figure}[t]
\floatconts
  {fig:tile_gallery}
  {\caption{The two highest-evidence patches of \method{} and of the \HE{}-only CONCH model in four test specimens that both models call correctly in at least two seeds. Each \HE{} patch is shown above the registered Ki-67 (mitotic score, nuclear grade) or p53 (TP53 status) patch. Below each IHC patch: share of DAB-positive nuclear pixels and its percentile within the slide (pct).}}
  {\includegraphics[width=\linewidth,height=0.76\textheight,keepaspectratio]{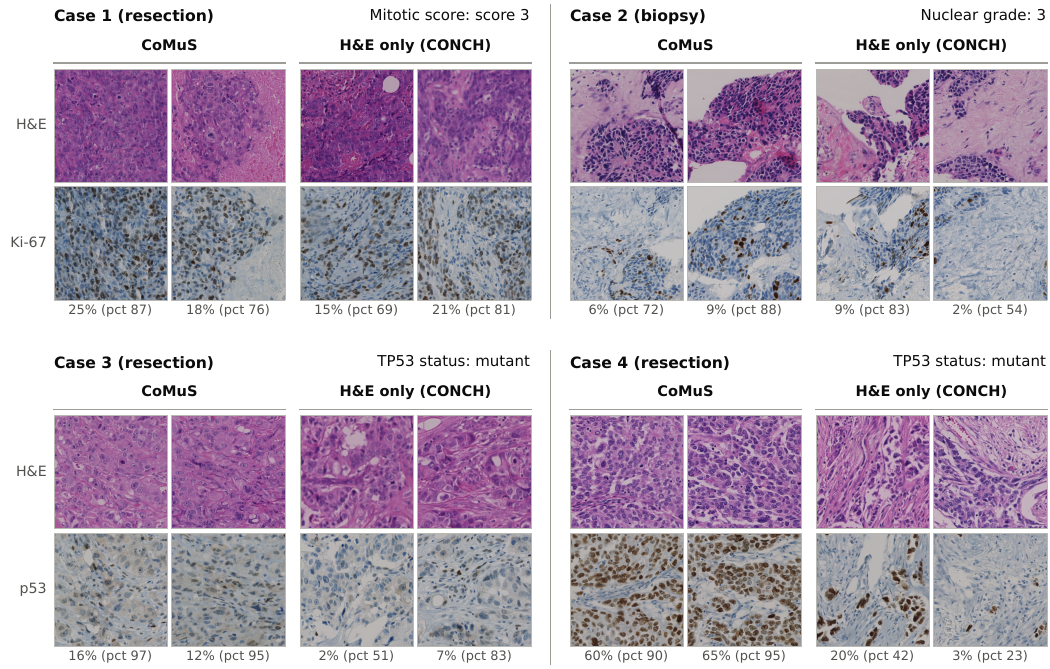}}
\end{figure}

\end{document}